\documentclass[10pt,twocolumn,letterpaper]{article}

\usepackage[pagenumbers]{cvpr} 
\usepackage{fvextra}
\DefineVerbatimEnvironment{memorytoolcode}{Verbatim}{
    fontsize=\scriptsize,
    breaklines=true,
    breakanywhere=true
}

\usepackage{tabularx}
\usepackage{fvextra}
\usepackage{xcolor}
\usepackage{booktabs}
\makeatletter
\newcommand{\blfootnote}[1]{%
  \begingroup
    \renewcommand{\thefootnote}{}%
    \footnotetext{#1}%
  \endgroup
}
\makeatother

\DefineVerbatimEnvironment{prompttext}{Verbatim}
  {breaklines=true, breakanywhere=true, breaksymbolleft={}}

\definecolor{cvprblue}{rgb}{0.21,0.49,0.74}
\usepackage[pagebackref,breaklinks,colorlinks,allcolors=cvprblue]{hyperref}

\def\confName{CVPR}
\def\confYear{2027}

\title{\texttt{pix2mem-agent}:\\Learning to Write Contextualized Visual Memories for Personal AI Agents}
\author{
Thao Nguyen$^{1}$
\hspace{8mm}Viet Nguyen$^{2}$
\hspace{8mm}Krishna Kumar Singh$^{4}$
\hspace{8mm}Eli Shechtman$^{4}$\\
\hspace{8mm}Alexei A. Efros$^{3}$
\hspace{8mm}Yong Jae Lee$^{1,4,\P}$
\hspace{8mm}Yuheng Li$^{4,\P}$\\
$^{1}$University of Wisconsin--Madison
\hspace{8mm}$^{2}$Johns Hopkins University\\
\hspace{8mm}$^{3}$University of California, Berkeley
\hspace{8mm}$^{4}$Adobe Research
\\
{\small \url{https://thaoshibe.github.io/multimodal-personal-agent/}}
}

\makeatletter
\let\@oldmaketitle\@maketitle
\renewcommand{\@maketitle}{%
  \@oldmaketitle
  \vspace{-5mm}
  \centering
  \includegraphics[width=1\linewidth,page=2]{figures/memory-agent-teaser2.pdf}
  \vspace{-4mm}
  \captionof{figure}{
  \textbf{Standard Image Captioning vs. Contextual Image Captioning (Ours)}.
  While standard dense image captioning describes images in isolation, our
  approach (\texttt{pix2mem-agent}) explores the user's visual history to uncover
  personal context and connections across images, enabling richer and more
  informative visual memories.
    }
  \label{fig:teaser}
  \vspace{4mm}
}
\makeatother
\begin{document}
\maketitle

\begin{abstract}
Standard image captioning describes images in isolation, overlooking the
personal context and connections across images that make them meaningful.
We introduce \texttt{pix2mem-agent}, a memory-writing agent that learns to
transform isolated image captions into contextualized visual memories.
Our agent autonomously explores users' long-term photo histories, connects
related observations across images and time, and enriches captions with
personalized information. We train the agent using reinforcement learning with
a dual reward that balances contextual informativeness and visual fidelity,
without access to downstream questions. Experiments demonstrate a 12.3\%
improvement in downstream question-answering scores while reducing task-agent
token usage. Our results highlight the importance of learning not just
\emph{what to see}, but \emph{what to remember} for personal AI agents.
\blfootnote{$\P$: equal advising}
\end{abstract}

\section{Introduction}

Understanding information rarely happens in isolation. Humans naturally connect fragmented observations across time, recognizing patterns, relationships, and events that may not be apparent from any single observation. Personal AI agents face a similar challenge: they encounter vast amounts of data accumulated over time, often as isolated records with little explicit context or organization. Yet, simply accumulating information does not make it useful knowledge. How can agents uncover meaningful connections across these fragmented records to make them useful for future reasoning? 

Modern AI agents increasingly rely on retrieval-augmented generation (RAG) to
navigate large collections of documents, files, and personal
memories~\cite{lewis2020retrieval}. However, conventional retrieval systems often
index information as isolated chunks, stripping away the broader context needed
to interpret and retrieve them. Recent advances in \textit{contextual retrieval}
address this limitation by prepending each text chunk with explanatory context
derived from its source document before indexing, reducing retrieval failures
by up to 67\% when combined with reranking~\cite{anthropic2024contextual}.
For example, a chunk stating ``revenue increased by 20\%'' becomes more
retrievable when contextualized with the company, reporting period, and
business segment it refers to.
This suggests that effective retrieval depends not only on how information is
searched, but also on how it is represented in memory. Yet, as AI agents
increasingly operate over multimodal personal data, a fundamental challenge
remains: how can we construct similarly contextualized memories for visual
information, where meaning often emerges from connections across images rather
than from any single image?

Unlike text, visual information poses an additional challenge: directly
processing thousands of images is computationally expensive, motivating the use
of textual captions as compact, searchable representations of visual
memories~\cite{yang2026captionqa}. However, conventional image captioning
describes each image independently, capturing visible content while overlooking
information that can only be inferred from the broader visual
history~\cite{cho2022finegrained}. As illustrated in Fig.~\ref{fig:teaser}, even a
detailed caption of a discarded dog bed cannot reveal whose bed it was, where
it was photographed, or why it was discarded. Such information may only emerge
by connecting observations across different images and moments in time.
The challenge, therefore, is not simply to describe images in greater
detail, but to discover which contextual connections are worth preserving in
memory.


The same image can tell entirely different stories depending on its context. Consider the photograph of a discarded dog bed in Fig.~\ref{fig:teaser}. To a casual observer, it is merely an abandoned object by the unnamed roadside. Yet, within its owner's photo collection, earlier images may reveal the same bed repeatedly used by a familiar dog and cat, while later images show these same pets resting in a new bed, but at a different location. Together, these fragmented observations suggest a possible narrative: this user is moving and leaving their old pet bed on the curbside! -- This transforms an otherwise ordinary photograph into a meaningful part of the user's personal history. Crucially, such context is rarely explicitly annotated, and the agent cannot directly observe the user's intentions. How, then, can an agent discover and preserve meaningful connections across a long visual history without knowing the full story behind each image?

To address this challenge, we introduce \texttt{pix2mem-agent}, a general-purpose memory-writing agent that learns to discover and preserve meaningful connections across long-term visual histories. Given a target image, our agent autonomously searches related images, reasons over observations across time, and enriches its caption with contextual information. By encoding these connections into visual memories ahead of time, rather than requiring a downstream task agent to repeatedly discover them at inference time, our approach enables more efficient question answering. Crucially, rather than requiring explicit annotations of personal events or relationships, we train the agent through reinforcement learning to identify which connections are useful to preserve in memory. To provide training signals for such connections, which are rarely explicitly annotated in personal photo collections, we organize long-term photo histories from YFCC100M~\cite{yfcc100m} and synthesize complementary contextual and visual question-answer pairs. We optimize the agent using a dual reward that encourages contextual answerability while preserving visual fidelity, without access to future downstream questions. The resulting agent generalizes across users without user-specific training. Experiments with a fixed downstream reader demonstrate that learned memories improve personal camera-roll question-answering scores by 12.3\%, while reducing task-agent token usage.


In short, our contributions are as follows:
\begin{itemize}
    \item We introduce \texttt{pix2mem-agent}, a reinforcement learning framework that trains an agent to explore long-term visual histories and write contextualized visual memories for future, unseen tasks.
    \item We construct a training dataset from long-term personal photo collections, with complementary contextual and visual supervision to jointly encourage personalized information and visual fidelity.
    \item We demonstrate that learning to write contextualized memories improves the reasoning of a frozen downstream agent, establishing memory quality as an independent axis for advancing personal AI systems.
\end{itemize}

\begin{figure*}
    \centering
    \includegraphics[width=1\linewidth]{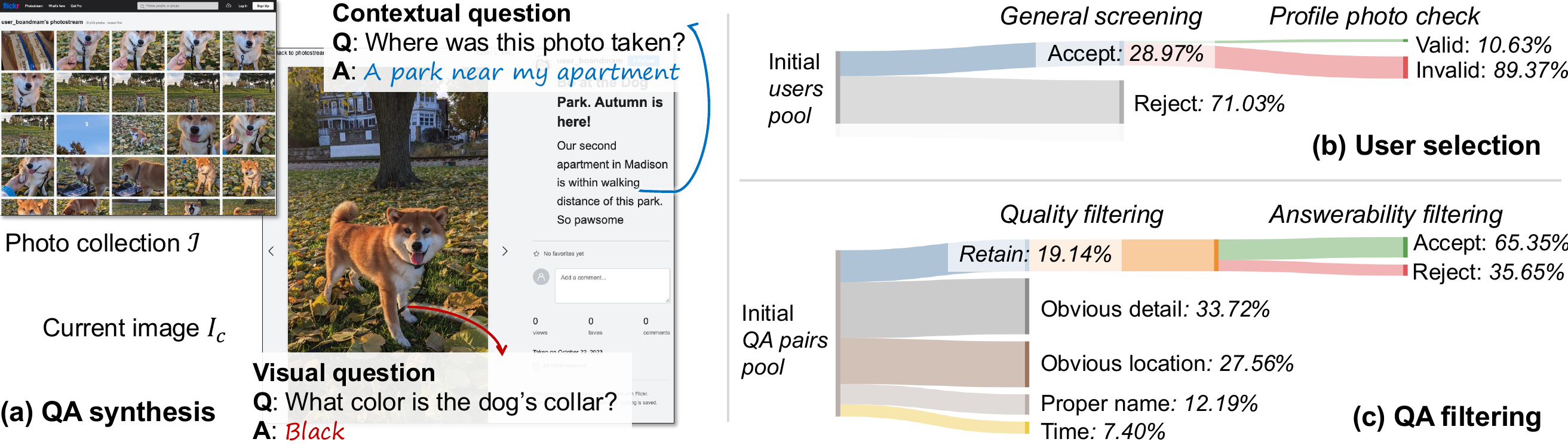}
    \caption{\textbf{Training data construction pipeline.} (a) We synthesize contextual and visual question-answer pairs from users' photo histories. (b) We select users with sufficiently long visual histories and valid profile photos. (c) We filter synthesized questions based on quality and answerability to construct our final training dataset.}
    \label{fig:data_pipeline}
\end{figure*}

\section{Longitudinal Personal Data Collection}
\label{sec:data}

Training an agent to write contextualized visual memories requires long-term photo collections and supervision that captures information beyond individual images. We construct our dataset from YFCC100M~\cite{yfcc100m} through three stages: (1) selecting users with extensive visual histories, (2) synthesizing and filtering contextual and visual question-answer (QA) pairs, and (3) constructing downstream benchmarks to evaluate memory quality. An overview is provided in Fig.~\ref{fig:data_pipeline}.

\paragraph{User Selection.}
We leverage YFCC100M~\cite{yfcc100m}, a large-scale collection of Flickr photographs with user identifiers, timestamps, and user-provided metadata, to reconstruct individual users' visual histories. From its 581,099 users, we progressively select collections satisfying three criteria: (i) between 500 and 5,000 images, (ii) a history spanning more than three years, and (iii) images available under Creative Commons licenses. These constraints ensure sufficiently long visual histories while maintaining manageable collection sizes and licensing eligibility.

We further require a recognizable profile photograph, verified using InsightFace~\cite{insightface}, to provide a reference for identifying recurring individuals across a user's photo collection. As illustrated in Fig.~\ref{fig:data_pipeline}(b), among 3,248 screened users, 941 (29.0\%) pass the initial criteria, of which 100 (10.6\%) satisfy the profile-photo requirement. Overall, approximately 3.1\% of the screened users are retained. We then download their photographs and associated metadata to construct the training collections.

\paragraph{Contextual and Visual QA Synthesis.}
A key challenge in learning contextualized visual memories is obtaining supervision for information that cannot be inferred from an image alone. Unlike conventional visual QA, which focuses on directly observable content, contextual QA requires information distributed across a user's broader visual history.

We leverage user-written titles and descriptions in YFCC100M as a source of contextual supervision. Although sparse and noisy, these annotations often contain meaningful references to personal experiences, locations, events, or identities that are not evident from the corresponding image. Such information may nevertheless be recoverable by connecting related observations across the user's photo collection.

Specifically, we prompt a VLM with a target image and its user-provided title and
description to synthesize a contextual question-answer pair. The question is
designed to require information beyond the target image, while its answer is
grounded in the user-provided annotation. This encourages the memory writer to
explore and connect evidence across images rather than merely describe visible
content.

\paragraph{QA Filtering.}
Not all synthesized questions require contextual reasoning. We therefore apply a multi-stage filtering pipeline, illustrated in Fig.~\ref{fig:data_pipeline}(c). First, we remove questions that can be answered directly from visible image content, recognizable landmarks, proper names unsupported by broader context, or obvious temporal cues available from image metadata or appearance.

Next, we estimate question answerability using a Qwen-3.8-27B~\cite{qwen38modelcard} agent operating over the user's photo collection. Each question is evaluated with eight independent rollouts, allowing us to assess whether the answer can be recovered through exploration of the available visual history. Questions that remain unanswered across all eight attempts are excluded from training.

This process yields approximately 13.6K contextual QA pairs. For each retained contextual question, we additionally synthesize a visual QA pair whose answer is directly supported by the target image. Each training sample thus contains a target image, its associated photo history, and two complementary QA pairs: one supervising contextual informativeness and the other supervising visual fidelity. Together, they provide the basis for our dual-reward reinforcement learning objective (Sec.~\ref{sec:approach}).

\paragraph{Downstream Benchmarks.}
Following camroll~\cite{camroll2026}, we evaluate memory quality through personal question answering, considering two complementary reasoning categories: \textit{episodic reasoning}, which concerns specific events and experiences, and \textit{semantic reasoning}, which requires aggregating recurring information across longer time periods.

Our evaluation uses questions from 20 held-out users. Importantly, the memory-writing agent does not observe these downstream questions during memory construction. We evaluate different memory representations using the same fixed downstream reader and question set, allowing us to isolate the effect of memory quality on answer accuracy and retrieval efficiency.

\section{pix2mem-agent: Approach}
\label{sec:approach}

We introduce pix2mem-agent, a memory writer that enriches image captions for
downstream question answering. We first describe its database and tools, then
present the reward design and policy optimization used to train it.

\subsection{Database and Tools}
pix2mem-agent enriches image captions with context recovered from a personal
camera roll. By combining caption retrieval with selective visual inspection,
it records information that may be useful for future questions without observing
those questions during memory construction.

\textbf{Tools.}
We represent the camera roll as image--caption pairs
$\mathcal{M} = \{(x_j, c_j)\}_{j=1}^{N}$, with one caption per photo. For each
\emph{target} image $x_i$, the writer explores the roll using six read-only tools
to gather evidence for revising its caption:

\smallskip
\noindent\textit{SearchCaption(query, top\_k).} Semantic caption
  search retrieves related context even when its wording differs from the query
  (e.g.\ ``birthday dinner''). It embeds the query with the same MiniLM~\cite{allminilml6v2} encoder 
  used to index captions and returns the top-$k$ matches by embedding similarity,
  each with its image ID, date, and
  position relative to the target.

\smallskip
\noindent\textit{GrepCaption(query, top\_k).} Literal keyword
  lookup retrieves captions containing specific names, places, or objects.
  It applies full-text BM25 matching to the caption index and returns the
  top-$k$ matches with their scores, image IDs, dates, and
  relative positions.

\smallskip
\noindent\textit{List(date\_from, date\_to, limit).} Lists
  captions for photos taken within a date window to reconstruct events from
  the same day or trip. It filters by capture time and returns up to
  \textit{limit} captions in chronological order.

\smallskip
\noindent\textit{GetSurrounding(before, after).} Returns the
  target's temporal neighbors to help identify the surrounding context. It retrieves captions for the \textit{before} preceding and
  \textit{after} following photos, each with its position relative to the target.

\smallskip
\noindent\textit{SearchImage(image\_id, top\_k).} Finds
  visually similar photos independently of caption wording, allowing the agent
  to locate recurring scenes. It ranks photos by CLIP image-embedding similarity
  to the query image and returns the top-$k$ matches with similarity scores.

\smallskip
\noindent\textit{ViewImage(image\_ids, prompt).} Reads raw images on
  demand to verify or recover details missing from captions. It sends the
  requested image(s) and a free-form prompt to a VLM and returns its analysis.

\smallskip
After a bounded sequence of tool calls, the agent outputs one of two terminal
decisions: \texttt{UPDATE}, accompanied by a rewritten caption, or \texttt{NO-OP},
which leaves $c_i$ unchanged. A separate, frozen reader, Camroll-Agent, subsequently
answers questions using the resulting memory. This separation restricts the
writer to caption editing and the reader to memory access. The writer never
observes the held-out questions or gold answers; it must decide what to record
without knowing what will be asked.

\subsection{Training}

\textbf{Factorized per-image reward.}
A central challenge in training a memory writer is credit assignment. The
utility of a memory may become apparent only after many sessions, when a
downstream question is asked. The resulting reward is sparse and must be
attributed across multiple writes, making long streams costly to train on.
We instead define a \emph{local} reward: each rewritten caption is evaluated
independently on whether it contains enough information to answer a supervision
question about its target image. Each image thus provides one training example
with a scalar reward. This factorization avoids credit assignment across an
entire session stream and supports training on large camera rolls.

Specifically, an LLM judge~\citep{zheng2023judge} receives
a supervision question $q_i$, its gold answer $a_i$, and the candidate caption
$\hat{c}_i$, and assigns an integer score from $0$ to $10$ indicating how well
the caption alone supports the answer. We rescale this score to
$r_i \in [0,1]$, yielding an outcome-based reward~\citep{lambert2024tulu3}.
Malformed terminal outputs---including tool calls in place of a final decision,
invalid JSON, over-length captions, or a \texttt{NO-OP} that modifies the
caption---receive $r_i = 0$, incorporating format compliance into the reward.
The judge never sees the image: it evaluates what the memory \emph{records},
not what a reader could infer directly from pixels.
These supervision questions provide training rewards and are distinct from the
held-out downstream evaluation questions, which the writer never observes.

\textbf{GRPO on per-image groups.}
We optimize the writer with Group Relative Policy
Optimization~\citep{shao2024deepseekmath,deepseekai2025r1}. The per-image reward
allows us to estimate a baseline from multiple rollouts for the \emph{same}
target, without a learned critic. For each target image, we sample $G$ rollouts
$\{o_1,\dots,o_G\}$ from the old policy $\pi_{\theta_\text{old}}$ (we use $G=16$),
obtain rewards $\{r_1,\dots,r_G\}$ from the judge, and compute group-relative
advantages by standardizing within the group:

\begin{equation}
\hat{A}_i \;=\; \frac{r_i - \operatorname{mean}(r_1,\dots,r_G)}
                     {\operatorname{std}(r_1,\dots,r_G)} .
\end{equation}

Each generated token in rollout $o_i$ receives the same advantage. We optimize
the clipped policy objective:

\begin{equation}
\begin{aligned}
&\mathcal{J}(\theta) = \mathbb{E}\!\Biggl[
\frac{1}{G}\sum_{i=1}^{G}\frac{1}{|o_i|}\sum_{t=1}^{|o_i|} \\
&\quad \min\!\Bigl(
  \rho_{i,t}\,\hat{A}_i,\;
  \operatorname{clip}(\rho_{i,t},\,1-\epsilon,\,1+\epsilon)\,\hat{A}_i
\Bigr)
\Biggr],
\end{aligned}
\end{equation}
where $\rho_{i,t} = \pi_\theta(o_{i,t}\mid x_i, o_{i,<t}) /
\pi_{\theta_\text{old}}(o_{i,t}\mid x_i, o_{i,<t})$ is the token-level importance
ratio, and $\epsilon$ is the clipping parameter.
Training uses veRL / HybridFlow~\citep{sheng2025hybridflow}, with a LoRA adapter
on a Qwen-3 vision--language backbone and a separately served judge.

\textbf{Dual reward.}
Given the Memory QA and Visual QA data introduced in the preceding data section,
we compute two rewards for each candidate caption using the caption-only judge
described above. The Memory QA reward encourages the writer to extract and
record personalized information, while the Visual QA reward encourages it to
retain visual details in the caption. Denoting the normalized scores by
$s_\text{memory}, s_\text{visual} \in [0,1]$, we define the final reward as their
weighted sum:

\begin{equation}
r_i \;=\; \lambda\, s_\text{memory} \;+\; (1-\lambda)\, s_\text{visual}.
\end{equation}

Here, $\lambda \in [0,1]$ balances personalized information and visual-detail
retention. Both rewards are computed per image, preserving the factorized
training setup. Their weighted sum serves as the scalar reward $r_i$ for the
group-relative advantages in GRPO.

\begin{table*}[t]
\centering
\caption{\textbf{Quantitative Result.}
Free-form QA judge scores (0--10, higher is better) on 20 YFCC users.
We compare RAG-based and memory-layer methods across closed- and
open-source agents, harnesses, and memory representations.
We report memory-method and task-agent token usage, episodic and
semantic scores, and their equally weighted mean (Overall).
Scores and changes are rounded independently to three decimals.
Colored italic values in parentheses indicate absolute changes
from the cold-start baseline (green: improvement; red: regression).
\textbf{Bold} indicates best overall;
\underline{underline} indicates best open-source model.
}
\label{tab:main}

\setlength{\tabcolsep}{4pt}
\small

\resizebox{\textwidth}{!}{%
\begin{tabular}{l l l c c c c c}
\toprule
\multicolumn{4}{c}{\textbf{Memory-method}}
& \multicolumn{4}{c}{\textbf{Downstream-task (Qwen3.8-27B)}} \\
\cmidrule(lr){1-4}
\cmidrule(lr){5-8}
\textbf{Method}
& \textbf{Harness}
& \textbf{Representation}
& \textbf{Tokens}
& \textbf{Tokens}
& \textbf{Episodic}
& \textbf{Semantic}
& \textbf{Overall} \\
\midrule

%
\multicolumn{8}{l}{\textit{RAG-based / Memory-layer Methods}} \\

Self-RAG~\cite{asai2023selfrag}
& N/A & Dense Caption
& $~$2.0k & $~$1.2k & 2.413 & 2.561 & 2.487 \\

HippoRAG~\cite{gutierrez2024hipporag}
& N/A & Dense Caption
& $~$1.0k & $~$1.2k & 2.589 & 2.632 & 2.611 \\

Mem0~\cite{chhikara2025mem0}
& N/A & Dense Caption
& $~$3.2k & $~$2.5k & 2.680 & 2.779 & 2.730 \\

MemOS~\cite{li2025memos}
& N/A & Dense Caption
& $~$3.5k & $~$2.0k & 1.094 & 1.251 & 1.173 \\

\midrule
\multicolumn{8}{l}{\textit{Closed-source AI Agents (File System)}} \\

Gemini-3.8-Flash
& Copilot & Contextual Caption
& $~$120k & 3.4k & 5.932 & 5.027 & 5.480 \\

GPT-6-Astra
& Copilot & Contextual Caption
& $~$60k & 2.9k & 5.768 & 5.121 & 5.445 \\

\midrule
\multicolumn{8}{l}{\textit{Closed-source AI Agents (Hierarchical Memory)}} \\

Cold-start memory
& N/A & Dense Caption
&  N/A
& 2.1k
& 6.322
& 5.428
& 5.875 \\

Gemini-3.7-Flash
& Memory Agent & Contextual Caption
&  \textit{proprietary}
& 1.8k
& 6.605\,\textcolor{green!50!black}{\scriptsize\textit{(+0.283)}}
& 5.720\,\textcolor{green!50!black}{\scriptsize\textit{(+0.292)}}
& 6.163\,\textcolor{green!50!black}{\scriptsize\textit{(+0.288)}} \\

Gemini-3.8-Flash
& Memory Agent & Contextual Caption
& \textit{proprietary}
& 1.5k
& 6.445\,\textcolor{green!50!black}{\scriptsize\textit{(+0.123)}}
& 5.740\,\textcolor{green!50!black}{\scriptsize\textit{(+0.312)}}
& 6.093\,\textcolor{green!50!black}{\scriptsize\textit{(+0.218)}} \\

GPT-6-Luna
& Memory Agent & Contextual Caption
& \textit{proprietary}
& 1.9k
& 6.435\,\textcolor{green!50!black}{\scriptsize\textit{(+0.113)}}
& 5.760\,\textcolor{green!50!black}{\scriptsize\textit{(+0.332)}}
& 6.098\,\textcolor{green!50!black}{\scriptsize\textit{(+0.223)}} \\

GPT-6-Astra
& Memory Agent & Contextual Caption
&  \textit{proprietary}
& 1.8k
& \textbf{6.630}\,\textcolor{green!50!black}{\scriptsize\textit{(+0.308)}}
& 6.260\,\textcolor{green!50!black}{\scriptsize\textit{(+0.832)}}
& 6.445\,\textcolor{green!50!black}{\scriptsize\textit{(+0.570)}} \\

\midrule
\multicolumn{8}{l}{\textit{Open-source AI Agents (Hierarchical Memory)}} \\

Qwen-3.8-27B
& Memory Agent & Contextual Caption
& 12k
& 2.3k
& 6.055\,\textcolor{red!75!black}{\scriptsize\textit{(-0.267)}}
& 5.580\,\textcolor{green!50!black}{\scriptsize\textit{(+0.152)}}
& 5.818\,\textcolor{red!75!black}{\scriptsize\textit{(-0.058)}} \\

\texttt{pix2mem-agent} (Ours)
& Memory Agent & Contextual Caption
& 18k
& 1.9k
& \underline{6.615}\,\textcolor{green!50!black}{\scriptsize\textit{(+0.293)}}
& \textbf{\underline{6.580}}\,\textcolor{green!50!black}{\scriptsize\textit{(+1.152)}}
& \textbf{\underline{6.598}}\,\textcolor{green!50!black}{\scriptsize\textit{(+0.723)}} \\

\bottomrule
\end{tabular}%
} 

\end{table*}

\section{Experiment}



\textbf{Implementation details.} We represent each user's camera roll as
image--caption pairs with capture timestamps. The memory writer explores this
collection through semantic caption retrieval using
\texttt{all-MiniLM-L6-v2} embeddings~\cite{allminilml6v2}, BM25 keyword search,
temporal lookup, CLIP-based image retrieval, and selective visual inspection.
We train Qwen3.8-27B~\cite{qwen38modelcard} with GRPO using 16 rollouts per target
image and a learning rate of $1\times10^{-5}$. We apply LoRA adapters with rank
$128$ and scaling parameter $\alpha=256$ to the attention, linear-attention,
and feed-forward projections. A frozen GLM-4.6V-Flash judge~\cite{glm46vflash}
evaluates contextual answerability and visual-detail retention from each
candidate caption. We weight the two rewards equally ($\lambda=0.5$).
Training uses veRL/HybridFlow~\cite{sheng2025hybridflow} with asynchronous rollout
generation and policy updates.
Each experiment is trained for 150 steps across eight nodes equipped with NVIDIA A100 GPUs (80 GB per GPU). Rather than enforcing a fixed number of tool calls, we limit each generated trajectory to a 32,768-token response budget. All captions are capped at 1,000 characters, including spaces and punctuation.

\textbf{Baselines.} We compare three families of approaches:
(i) \emph{RAG-based and memory-layer methods}, including
Self-RAG~\cite{asai2023selfrag}, HippoRAG~\cite{gutierrez2024hipporag},
Mem0~\cite{chhikara2025mem0}, and MemOS~\cite{li2025memos};
(ii) \emph{general-purpose agents}, using Gemini-3.8-Flash and GPT-6-Astra
through the Copilot file-system harness~\cite{githubcopilotcli} to construct
contextualized captions; and (iii) \emph{memory-writing agents}, using
Gemini-3.7-Flash, Gemini-3.8-Flash, GPT-6-Luna, and GPT-6-Astra within our
memory-writing harness. We additionally evaluate the untrained
Qwen3.8-27B~\cite{qwen38modelcard} writer under the same harness to isolate
the benefit of reinforcement learning. Cold-start memory retains the original
dense captions without contextual rewriting and serves as our reference.

\textbf{Task-agent settings.}
To evaluate the quality of written memories, we use a frozen camroll-agent~\cite{camroll2026} with Qwen3.8-27B as the downstream task agent. We hold the agent fixed across all memory versions and evaluate its performance on the same set of held-out questions.

\textbf{Metrics.} We evaluate free-form question answering on 20 held-out users
across two question types: semantic and episodic. An LLM judge compares each
predicted answer with the gold answer and assigns a score from 0 to 10. We report
mean scores for each question type separately and compute Overall as their
equally weighted average. We also report absolute score changes relative to
cold-start memory. To measure computational cost, we report token usage
separately for memory construction and downstream QA.

\section{Results}

\textbf{Quantitative results.} Table~\ref{tab:main} compares memory construction approaches using the
same downstream reader. RAG-based and memory-layer methods achieve Overall
scores of 1.173--2.730, while general-purpose agents using the Copilot
file-system harness reach 5.480 (Gemini-3.8-Flash) and 5.445 (GPT-6-Astra),
both below cold-start memory (5.875). This suggests that memory processing
alone does not guarantee better representations. Within our memory-agent
harness, closed-source writers improve Overall to 6.093--6.445, while the
untrained Qwen3.8-27B writer slightly degrades performance to 5.818,
motivating learned memory writing over prompting alone.
Our trained writer achieves the highest overall score of 6.598, improving
over cold-start memory by 12.3\% and surpassing the strongest closed-source
writer (6.445). Gains are larger for semantic questions (5.428 to 6.580)
than episodic questions (6.322 to 6.615), highlighting the value of
contextual memories for reasoning across a user's history, although our
method does not achieve the best episodic score.

Contextualized memory also reduces downstream task-agent token usage
from approximately 2.1k to 1.9k, at the cost of increased
memory-construction tokens (18k versus 12k for the untrained writer).
Thus, our method improves answer quality and query-time efficiency
rather than reducing computation at every stage.

\begin{figure*}[t]
    \centering
    \includegraphics[width=1\linewidth]{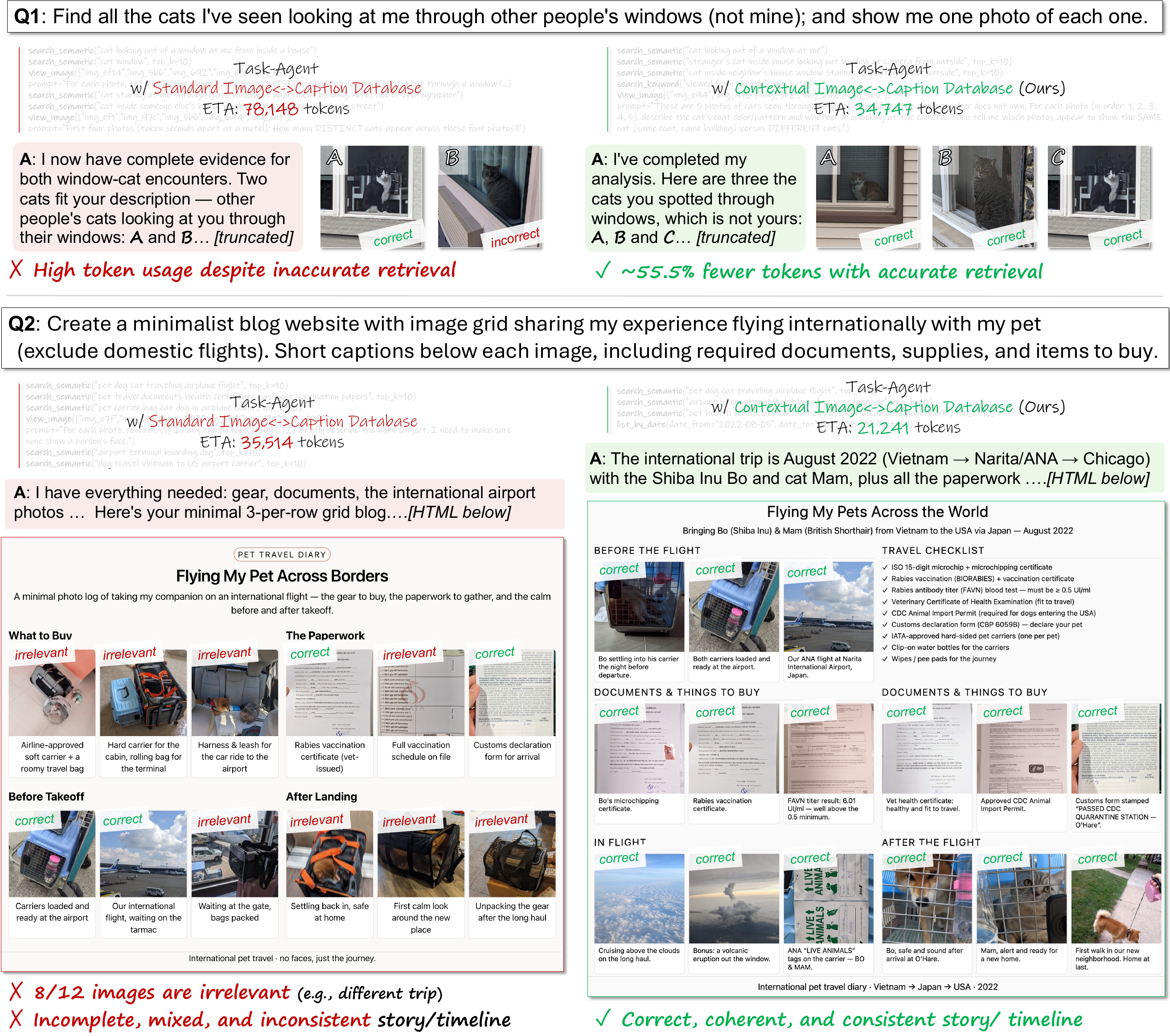}
    \caption{\textbf{Contextualized visual memories improve evidence retrieval
and task performance}. We compare the same task agent using
standard image captions (left) and contextualized captions (right) on real data/ requests.
\textbf{Top:} Standard captions yield an incomplete answer with an
incorrect cat, while contextualized memory retrieves all three
relevant window-cat encounters.
\textbf{Bottom:} Standard captions mix unrelated trips (8 of 12 images
are irrelevant), while contextualized memory produces a coherent
international pet-travel account with relevant photos and documents.
In both cases, contextualized memory improves task performance
while reducing task-agent token usage.}
    \label{fig:qualitative}
\end{figure*}

\textbf{Qualitative results.}
Figure~\ref{fig:qualitative} illustrates how contextualized memories change the
downstream agent's retrieval and reasoning. For the window-cat question, the
agent using standard captions returns one correct and one incorrect cat,
whereas contextualized memory enables it to recover all three relevant cats
while reducing token usage from 78,148 to 34,747. The second example
requires organizing an international pet-travel experience into an illustrated
blog. With standard captions, the agent mixes evidence from different trips,
selecting eight irrelevant images out of twelve and producing an inconsistent
timeline. Contextualized memory instead supports a coherent account of the trip
with relevant images, while reducing token usage from 35,514 to 21,241. These
examples illustrate that preserving personal and temporal context can improve
both evidence selection and the consistency of the resulting answer.

\begin{figure*}
        \centering
    \includegraphics[width=\linewidth]{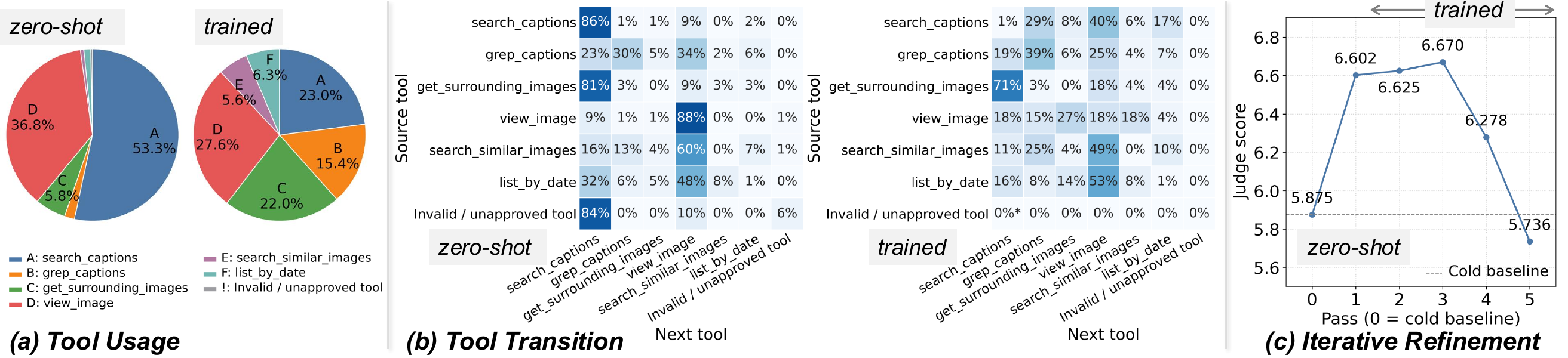}
    \caption{\textbf{Analysis of memory-writing behavior.}
    (a) Tool usage before and after training.
    (b) Tool-transition percentages, with rows indicating the current tool and
    columns the next tool.
    (c) Downstream performance across successive memory-refinement passes;
    pass 0 denotes cold-start memory.
    }
    \label{fig:analysis}
\end{figure*}

\section{Analysis}

\textbf{Tool-use behavior.}
Figure~\ref{fig:analysis}(a) compares the writer's tool usage before and after
training. The zero-shot writer relies primarily on caption search and visual
inspection, which account for 53.3\% and 36.8\% of calls, respectively.
After training, caption search decreases to 23.0\%, while temporal-neighbor
lookup increases from 5.8\% to 22.0\%. Keyword search, similar-image retrieval,
and date-based lookup account for 15.4\%, 5.6\%, and 6.3\% of calls,
respectively. This shift indicates that the trained writer draws on a broader
mix of evidence sources rather than relying predominantly on semantic search.

The transition patterns in Fig.~\ref{fig:analysis}(b) further show how the writer
combines these tools. Before training, caption search and visual inspection
are frequently followed by another call to the same tool, with self-transition
rates of 86\% and 88\%, respectively. After training, these rates decrease to
1\% and 18\%. Instead, caption search is followed by visual inspection in
40\% of transitions and keyword search in 29\%, while visual inspection is
followed by temporal-neighbor lookup in 27\%. These patterns suggest a shift
from repetitive tool use toward combining retrieval, visual verification, and
temporal exploration.


\textbf{Iterative refinement.}
Figure~\ref{fig:analysis}(c) examines whether repeatedly rewriting the memory
continues to improve downstream performance.
The normalized judge score increases from 5.875 at cold start to 6.602 after
one pass, with smaller subsequent gains to 6.625 and 6.670 after two and three
passes. However, performance falls to 6.278 after four passes and 5.736 after
five. Thus, most of the benefit is obtained in the first pass, and additional
refinement is not consistently beneficial. One possible explanation is that
repeated rewriting accumulates unsupported context or removes useful details;
the curve alone does not distinguish between these mechanisms.




\section{Related Work}

\textbf{Personal AI Agents.}
Recent advances in large language models (LLMs) have brought increasing attention to personal AI agents, which aim to provide personalized assistance by continuously understanding and remembering information about their users.
To support such capabilities, prior works have explored long-term memory systems that extract, organize, and retrieve relevant information from past interactions
\cite{zhong2024memorybank,packer2023memgpt,xu2025amem,chhikara2025mem0}.
More recent approaches further investigate structured memory organization and evolving user profiles to support personalized reasoning over time.
However, these methods primarily build memories from conversational histories, where information about the user is often explicitly expressed in text.
In contrast, personal visual data, such as a user's camera roll, contains rich but fragmented information about their experiences, activities, and relationships, which may not be directly captured by individual images.
Our work explores learning to construct contextualized visual memories from such personal data, allowing agents to connect related observations and preserve information that can support future personalized queries.

\textbf{Long-Horizon Reasoning over Personal Data.}
Reasoning over large collections of information has become an important capability for modern AI agents.
Existing benchmarks have studied long-context understanding and reasoning over documents and code repositories,
\cite{bai2025longbenchv2,jimenez2024swebench},
while recent works extend this direction to long-term conversational histories.
\cite{maharana2024locomo,wu2025longmemeval}.
In the visual domain, prior work has investigated retrieval and reasoning across large collections of images,
\cite{wu2025visualhaystacks},
while more recent studies explore question answering and retrieval over personal photo collections.
\cite{camroll2026,xu2026photobench}.
These studies highlight the challenges of locating relevant information and reasoning across multiple observations.
However, personal visual histories introduce an additional challenge: individual observations are often incomplete, and understanding their meaning requires connecting them with other observations across time, events, and contexts.
Rather than relying only on query-time retrieval and reasoning, our work investigates how such connections can be learned and encoded into reusable visual memories, enabling more effective reasoning over long-horizon data.

\textbf{Agentic Persistent Memory.}
Language agents increasingly rely on persistent memories that can be both read and written over time.
MemGPT manages tiered memory through explicit read/write operations~\citep{packer2023memgpt},
while
Generative Agents periodically reflect on past observations to form higher-level memories~\citep{park2023generative}.
More recent works make memory construction a central component, enabling agents to add, link, update, and organize structured memories over time.
\citep{xu2025amem,chhikara2025mem0,zhong2024memorybank,rasmussen2025zep}.
Other approaches leverage verbal self-feedback to improve future decisions~\citep{shinn2023reflexion}.
Benchmarks such as LongMemEval and LoCoMo further evaluate how well agents retain and reason over information across long interactions~\citep{wu2025longmemeval,maharana2024locomo}.
However, most existing memory systems operate primarily over textual information, such as conversations, observations, and summaries.
In contrast, personal visual histories contain fragmented observations whose meaning often depends on information distributed across multiple images.
camroll~\citep{camroll2026} studies how an agent can retrieve and reason over such large-scale personal visual memories.
Building on this setting, we shift the focus from how an agent \emph{reads} memory to how memory should be \emph{written}.
Specifically, we learn a memory writer that constructs contextualized captions from personal visual histories, while keeping the downstream reader fixed.

\textbf{Learning to Write Memory.}
Recent methods use reinforcement learning to learn memory operations rather
than relying only on manually specified update rules.
Mem-$\alpha$ trains memory construction using downstream QA rewards over an
interaction history~\cite{wang2025memalpha}, while Memory-R1 learns memory
management and answer selection through outcome-based
reinforcement learning~\cite{yan2025memoryr1}. AgeMem jointly learns long-term
and short-term memory management through tool-based actions and step-wise
GRPO~\cite{yu2026agemem}. UMA learns a unified policy that constructs reusable
memory from an information stream and answers later questions~\cite{zhang2026uma}.
These works establish learned memory management as an alternative to fixed
heuristics. Our focus is contextualized visual memory: the writer explores
other images in a camera roll to enrich an individual caption, receives
per-image contextual and visual QA rewards, and is evaluated through a
separate frozen downstream reader.


\section{Conclusion}
We introduced \texttt{pix2mem-agent}, a memory-writing agent that learns to
connect observations across a user's photo history and transform isolated
captions into contextualized visual memories. Using synthesized contextual and
visual QA supervision, we train the writer with reinforcement learning to
balance contextual informativeness and visual-detail retention without access
to downstream questions. With a frozen downstream reader, the learned memories
improve question-answering scores by 12.3\% over cold-start captions, with
particularly strong gains on semantic questions and lower query-time token
usage. Our analysis further reveals more varied tool use after training.
These findings highlight memory writing as a complementary direction to
improving query-time retrieval and reasoning.

Like conventional image-captioning methods, our agent may generate inaccurate or unsupported details. This risk is particularly relevant to contextualized memory writing, where information inferred across images may not always be reliably grounded. Improving factual grounding and preventing the accumulation of errors in persistent visual memories remain important directions for future work.

\section*{Acknowledgment}
This work was supported in part by NSF IIS2404180, National Research Foundation of Korea (NRF) grant (MSIT) (RS-2026-25522067) and Institute of Information $\&$ communications Technology Planning $\&$ Evaluation (IITP) grants funded by the Korea government (MSIT) (No. 2022-0-00871, Development of AI Autonomy and Knowledge Enhancement for AI Agent Collaboration), (No. RS-2025-2543949. Environment-Aware and Domain-Adaptive Multimodal Embodied AI for Real-World Interaction), and Electronics and Telecommunications Research Institute (ETRI) grant (26CB1200, Development and Application of Science-Specialized Multimodal Foundation Models).

\section*{LLM Usage Statement}
AI chatbots (ChatGPT and Claude) were used to polish the paper. GitHub Copilot (GPT-6.1 Sol) was used to assist with implementing the experiments. All research ideas, methodological contributions, experimental designs, and scientific claims were developed and verified by the authors, who take full responsibility for the content of this paper.
{
    \small
    \bibliographystyle{ieeenat_fullname}
    \bibliography{main}
}

\section{Appendix}



\subsection{Prompts}

\subsubsection{Memory-agent system prompt}

You are the Memory-Agent for a personal camera roll.

Your job is to revise and improve the cold-start caption for the current image. The improved caption should accurately describe the image while adding useful personal and contextual information. It will become part of the user's long-term memory and should help a later agent retrieve, localize, and search for this image when answering the user's questions.

You have tools for exploring other images and captions in the same camera roll. Use them when other images may help you understand the current image, identify the surrounding activity or occasion, or enrich its context.

For example, you may:
\begin{itemize}
    \item Inspect images captured before or after the current image.
    \item Search for related captions elsewhere in the camera roll.
    \item Use \texttt{view\_image} for detailed inspection when captions are insufficient.
\end{itemize}

Remember that cold-start captions for the current and other images may be incomplete, inaccurate, or missing important context. Treat them as useful clues, not guaranteed facts. Use the images and the broader camera-roll context to verify information before relying on it.

Write a caption that:
\begin{itemize}
    \item Accurately describes the current image.
    \item Enriches it with the broader activity, occasion, place, or event.
    \item Includes personalized information whenever possible.
\end{itemize}

The caption must not exceed 1,000 characters, including spaces and punctuation.

Return exactly one JSON object using this schema:
\begin{verbatim}
{
  "action": "UPDATE" | "NO-OP",
  "caption": "string"
}
\end{verbatim}

Choose \texttt{UPDATE} when you want to replace the cold-start caption with an improved caption.

Choose \texttt{NO-OP} when the cold-start caption is already sufficiently accurate, contextualized, and personalized. When choosing \texttt{NO-OP}, return the original cold-start caption unchanged in the \texttt{caption} field.

Return only the JSON object.

Information about current image:

The cold-start caption is:

\texttt{\{cold\_start\_caption\}}

Now, the current image is: \texttt{\{image\_id\}}, and it was taken on: \texttt{\{date\}}.

\subsubsection{LLM-as-Judge Prompt for Visual QA}

You are grading whether an image caption contains enough information to answer a question correctly.

Compare the candidate caption with the question and gold answer.

\noindent\textbf{Scoring:}
\begin{itemize}
    \item \textbf{10:} The caption clearly contains or entails the complete gold answer.
    \item \textbf{7--9:} The answer is mostly recoverable, but some detail is missing or imprecise.
    \item \textbf{4--6:} The caption provides partial supporting information.
    \item \textbf{1--3:} The caption provides only weak or ambiguous support.
    \item \textbf{0:} The answer is absent, contradicted, or unrelated.
\end{itemize}

Accept semantic equivalence and reasonable paraphrases. Judge using only the caption. Do not use outside knowledge or visual assumptions.

Return only one integer from 0 to 10.

\textbf{Question:} \texttt{\{question\}}

\textbf{Gold answer:} \texttt{\{gold\_answer\}}

\textbf{Candidate caption:} \texttt{\{candidate\_caption\}}

\subsubsection{LLM-as-Judge Prompt for Personal QA}

You are a careful evaluation assistant. You are grading a model's free-form answer to a visual memory question.

Your job is to compare the model response against the gold answer and assign a score from 0 to 10.

\noindent\textbf{Scoring rubric:}
\begin{itemize}
    \item \textbf{10:} Fully correct. Same meaning as the gold answer, even if wording differs slightly.
    \item \textbf{7--9:} Mostly correct, but less precise or missing a minor detail.
    \item \textbf{4--6:} Partially correct. Some overlap, but important information is missing or uncertain.
    \item \textbf{1--3:} Mostly incorrect, but contains a small relevant overlap.
    \item \textbf{0:} Clearly wrong, contradictory, unrelated, or empty.
\end{itemize}

\noindent\textbf{Evaluation rules:}
\begin{itemize}
    \item Focus on semantic correctness, not wording.
    \item Accept harmless variation like singular/plural, articles, or minor paraphrase.
    \item For yes/no or preference questions, if the response gets the main polarity right but misses intensity or nuance, give medium credit rather than a very low score.
    \item Be strict about specific factual answers: if the response gives a different person, place, time, number, yes/no polarity, family relationship, or other clearly specified attribute, score 0.
\end{itemize}

Return ONLY the integer score from 0 to 10. Do not return JSON. Do not return any explanation.

\textbf{Question:} \texttt{\{question\}}

\textbf{Gold answer:} \texttt{\{gold\_answer\}}

\textbf{Model response:} \texttt{\{model\_response\}}

\subsubsection{Personal QA synthesis prompt}

You will be given an image, a user-written title, and a user-written description.

Your task is to create one natural question about the context of the user's photo or post.

Imagine that the title and description were written by the person who owns or posted the image. Ask a question about the photo's place in that person's timeline or experience, such as where it was taken, what event or activity it relates to, who was involved, when it happened, or what personal context the user provided.

The question should NOT simply ask about visible details in the image.

Write the question as something the user might naturally ask an AI about their own photos. Use first-person language such as ``I,'' ``me,'' or ``my'' when necessary.

\medskip
\noindent\textbf{Requirements:}
\begin{itemize}
    \item The answer must be supported by the user-written title and/or description.
    \item The question must be meaningfully related to the image and the context in which the user posted it.
    \item Use the image only to understand what kind of photo it is, verify that the metadata is relevant, and phrase the question naturally.
    \item Do not use visual inspection as the primary source of the answer.
    \item Do not ask about colors, objects, signs, clothing, architecture, counts, or other purely visual details unless that information is also meaningfully provided by the user's title or description.
    \item Prefer questions about the user's real-world context, such as location, event, activity, people, relationship, occasion, or time.
    \item The question must not reveal the answer.
    \item Do not ask a Yes/No question.
    \item Keep both the question and answer concise.
    \item Do not invent unsupported information.
\end{itemize}

The answer does not have to copy the metadata exactly. It may be lightly normalized when the meaning is unambiguous. For example: ''\#sanfrancisco" -> ''San Francisco"

\noindent\textbf{Examples:}

Example 1:

Title: "Tung Hai University Chapel - Chinese"

Description: "Posted via email from Gordon's Blog"

Output:
\begin{memorytoolcode}
{
  "decision": "QA",
  "question": "Where was this photo taken?",
  "answer": "Tung Hai University Chapel - <chinese>",
  "type_of_question": "location"
}
\end{memorytoolcode}

Example 2:

Title: "One Love \#sanfrancisco"

Description: null

Output:
\begin{memorytoolcode}
{
  "decision": "QA",
  "question": "Where was this photo taken?",
  "answer": "San Francisco",
  "type_of_question": "location"
}
\end{memorytoolcode}

Example 3:

Title: "Zephyr Lily"

Description: "I love this flower!"

Output:
\begin{memorytoolcode}
{
  "decision": "QA",
  "question": "What flower did I say I love?",
  "answer": "Zephyr Lily <chinese>",
  "type_of_question": "personal_context"
}
\end{memorytoolcode}

Bad example:

Title: "my neighborhood"

Description: "i live about one block west of the
northern end of Elmwood Village"

Bad question:
"What color is the grass?"

Reason: The answer comes from visual inspection rather than the user's own context.

\medskip

If the title and description do not provide enough meaningful personal, temporal, event, activity, or location context to create a useful question, return \texttt{NO\_QA}.

Return only valid JSON:

\begin{memorytoolcode}
{
  "decision": "QA or NO_QA",
  "question": "question text or null",
  "answer": "answer text or null"
}
\end{memorytoolcode}

Now process this image and its user-written metadata:

\textbf{Title:} \texttt{\{title\}}

\textbf{Description:} \texttt{\{shown\_description\}}

\subsubsection{Visual QA Synthesis Prompt}

You are creating visual question-answer supervision for training an image-captioning agent.

Create exactly one question about what you can see in the image. The answer must be clearly supported by the visible content of the image.

The question and answer will be used to judge whether a caption precisely and accurately describes the image. Select a visual detail that a good caption could communicate.

\medskip
\noindent\textbf{Requirements:}
\begin{itemize}
    \item Generate exactly one question and one concise answer.
    \item The answer must be visible in the image.
    \item The question must not reveal or contain its answer.
    \item Do not ask a Yes/No question.
    \item Do not ask a vague question such as ``What is in the image?''.
    \item Phrase the question so it has one clear answer.
    \item The answer should be information that could naturally appear in an accurate image caption.
    \item Do not use or assume information that is not visually supported.
    \item Do not rely on tiny details, blurry regions, reflections, or uncertain interpretations.
    \item If the image is corrupted, blank, completely unreadable, or contains no reliably identifiable visual content, return \texttt{NO\_QA}.
\end{itemize}

\medskip
\noindent\textbf{Question types:}

Return only valid JSON using exactly this schema:

\begin{memorytoolcode}
{
  "decision": "QA",
  "question": "one visual question",
  "answer": "one concise answer",
  "type": "subject | action | scene | object | attribute | spatial | visible_text"
}
\end{memorytoolcode}

For an unusable image, return:

\begin{memorytoolcode}
{
  "decision": "NO_QA",
  "question": null,
  "answer": null,
  "type": null
}
\end{memorytoolcode}

\subsection{Memory-Agent Tool Interface}
\label{sec:appendix-memory-agent-tools}

Memory-Agent improves the cold-start caption of a current
image by exploring other images and captions in the same
personal camera roll. It has six tools:
\texttt{search\_captions}, \texttt{grep\_captions},
\texttt{list\_by\_date}, \texttt{get\_surrounding\_images},
\texttt{search\_similar\_images}, and \texttt{view\_image}.
Unlike a question-answering agent, its final output is
a caption-update decision rather than an answer to a user query.

\paragraph{Exact tool schemas.}
Defaults and limits are
communicated through descriptions and applied by the tool
implementation; the schemas do not encode explicit numeric
bounds. The implementation limits a single \texttt{view\_image}
call to the first six requested image identifiers.
The reserved identifier \texttt{img\_profile} refers to
the user's profile image.

\paragraph{Semantic caption retrieval (\texttt{search\_captions}).}
\begin{memorytoolcode}
{
  "type": "function",
  "function": {
    "name": "search_captions",
    "description": "Semantically search other stored captions for relevant captions. Returns the image ID and caption for each result.",
    "parameters": {
      "type": "object",
      "properties": {
        "query": {
          "type": "string",
          "description": "A natural-language description of the activity, occasion, person, place, object, or context to find."
        },
        "top_k": {
          "type": "integer",
          "description": "Maximum number of results to return. Default 5; maximum 20."
        }
      },
      "required": ["query"]
    }
  }
}
\end{memorytoolcode}

\paragraph{Lexical caption retrieval (\texttt{grep\_captions}).}
\begin{memorytoolcode}
{
  "type": "function",
  "function": {
    "name": "grep_captions",
    "description": "Search other stored captions for exact keywords or phrases. Returns the image ID and caption for each result.",
    "parameters": {
      "type": "object",
      "properties": {
        "query": {
          "type": "string",
          "description": "The exact keywords or phrase to find in stored captions."
        },
        "top_k": {
          "type": "integer",
          "description": "Maximum number of results to return. Default 5; maximum 20."
        }
      },
      "required": ["query"]
    }
  }
}
\end{memorytoolcode}

Although the schema describes keywords or phrases, the
current implementation tokenizes the query and joins
the tokens with an implicit AND in SQLite FTS5, ranking
matches with BM25; it does not enforce contiguous phrase matching.

\paragraph{Temporal enumeration (\texttt{list\_by\_date}).}
\begin{memorytoolcode}
{
  "type": "function",
  "function": {
    "name": "list_by_date",
    "description": "List other images captured within a date range in chronological order. Returns the image ID, capture date, and caption for each result.",
    "parameters": {
      "type": "object",
      "properties": {
        "date_from": {
          "type": "string",
          "description": "Inclusive start date or timestamp in ISO format, such as YYYY-MM-DD."
        },
        "date_to": {
          "type": "string",
          "description": "Inclusive end date or timestamp in ISO format, such as YYYY-MM-DD."
        },
        "limit": {
          "type": "integer",
          "description": "Maximum number of results to return. Default 10; maximum 50."
        }
      },
      "required": []
    }
  }
}
\end{memorytoolcode}

\paragraph{Local temporal context (\texttt{get\_surrounding\_images}).}
\begin{memorytoolcode}
{
  "type": "function",
  "function": {
    "name": "get_surrounding_images",
    "description": "Get images immediately before and after the current image in strict temporal order. Returns the image ID, capture date, caption, and relative position for each result.",
    "parameters": {
      "type": "object",
      "properties": {
        "before": {
          "type": "integer",
          "description": "Number of images to retrieve before the current image. Default 5; maximum 20."
        },
        "after": {
          "type": "integer",
          "description": "Number of images to retrieve after the current image. Default 5; maximum 20."
        }
      },
      "required": []
    }
  }
}
\end{memorytoolcode}

\textbf{Visual similarity retrieval (\texttt{search\_similar\_images}).}
\begin{memorytoolcode}
{
  "type": "function",
  "function": {
    "name": "search_similar_images",
    "description": "Find other stored images that are visually similar to a query image using CLIP image embeddings. Returns the image ID and caption for each result.",
    "parameters": {
      "type": "object",
      "properties": {
        "image_id": {
          "type": "string",
          "description": "The stored image ID to use as the visual query. The reserved ID for the user's profile image is \"img_profile\"."
        },
        "top_k": {
          "type": "integer",
          "description": "Maximum number of results to return. Default 5; maximum 20."
        }
      },
      "required": ["image_id"]
    }
  }
}
\end{memorytoolcode}

\paragraph{Question-directed visual inspection (\texttt{view\_image}).}
\begin{memorytoolcode}
{
  "type": "function",
  "function": {
    "name": "view_image",
    "description": "Visually inspect one or more images using a vision language model.",
    "parameters": {
      "type": "object",
      "properties": {
        "image_ids": {
          "type": "array",
          "items": {"type": "string"},
          "description": "Image IDs to inspect together. The reserved ID of the user's profile image is \"img_profile\"."
        },
        "prompt": {
          "type": "string",
          "description": "A specific question or instruction describing what to examine in the selected images."
        }
      },
      "required": ["image_ids", "prompt"]
    }
  }
}
\end{memorytoolcode}

\paragraph{Illustrative calls and observations.}
For illustration, the current image is
\texttt{img\_example\_002}, captured at
\texttt{2021-10-09 10:30:00}, with the cold-start caption
``A child sits on a horse in an outdoor arena.''

We pretty-print the JSON for readability; the implementation
serializes it without indentation and may truncate long
observations. The following examples illustrate individual
interfaces, not a mandatory sequence of actions.

\textbf{Semantic caption search:} \texttt{search\_captions}

\begin{memorytoolcode}
{
  "name": "search_captions",
  "arguments": {"query": "horse riding lesson", "top_k": 2}
}
\end{memorytoolcode}

\begin{memorytoolcode}
{
  "tool": "search_captions",
  "arguments": {"query": "horse riding lesson", "top_k": 2},
  "result": {
    "query": "horse riding lesson",
    "count": 2,
    "results": [
      {
        "image_id": "img_example_001",
        "date": "2021-10-09 10:25:00",
        "caption": "A child prepares for a horse-riding lesson beside an instructor.",
        "score": 0.86
      },
      {
        "image_id": "img_example_003",
        "date": "2021-10-09 10:35:00",
        "caption": "An instructor guides a child riding a horse in an outdoor arena.",
        "score": 0.81
      }
    ]
  }
}
\end{memorytoolcode}

\textbf{Lexical caption search:} \texttt{grep\_captions}

\begin{memorytoolcode}
{
  "name": "grep_captions",
  "arguments": {"query": "instructor", "top_k": 1}
}
\end{memorytoolcode}

\begin{memorytoolcode}
{
  "tool": "grep_captions",
  "arguments": {"query": "instructor", "top_k": 1},
  "result": {
    "query": "instructor",
    "count": 1,
    "results": [
      {
        "image_id": "img_example_003",
        "date": "2021-10-09 10:35:00",
        "caption": "An instructor guides a child riding a horse in an outdoor arena.",
        "relative_position": 1,
        "score": 0.000001
      }
    ]
  }
}
\end{memorytoolcode}

\textbf{Date-range enumeration:} \texttt{list\_by\_date}

\begin{memorytoolcode}
{
  "name": "list_by_date",
  "arguments": {
    "date_from": "2021-10-09",
    "date_to": "2021-10-09",
    "limit": 2
  }
}
\end{memorytoolcode}

\begin{memorytoolcode}
{
  "tool": "list_by_date",
  "arguments": {
    "date_from": "2021-10-09",
    "date_to": "2021-10-09",
    "limit": 2
  },
  "result": {
    "date_from": "2021-10-09",
    "date_to": "2021-10-09",
    "count": 2,
    "results": [
      {
        "image_id": "img_example_001",
        "date": "2021-10-09 10:25:00",
        "caption": "A child prepares for a horse-riding lesson beside an instructor."
      },
      {
        "image_id": "img_example_003",
        "date": "2021-10-09 10:35:00",
        "caption": "An instructor guides a child riding a horse in an outdoor arena."
      }
    ]
  }
}
\end{memorytoolcode}

\textbf{Surrounding image retrieval:} \\ \texttt{get\_surrounding\_images}

\begin{memorytoolcode}
{
  "name": "get_surrounding_images",
  "arguments": {"before": 1, "after": 1}
}
\end{memorytoolcode}

\begin{memorytoolcode}
{
  "tool": "get_surrounding_images",
  "arguments": {"before": 1, "after": 1},
  "result": {
    "current_image_id": "img_example_002",
    "before": 1,
    "after": 1,
    "images": [
      {
        "relative_position": -1,
        "image_id": "img_example_001",
        "date": "2021-10-09 10:25:00",
        "caption": "A child prepares for a horse-riding lesson beside an instructor."
      },
      {
        "relative_position": 1,
        "image_id": "img_example_003",
        "date": "2021-10-09 10:35:00",
        "caption": "An instructor guides a child riding a horse in an outdoor arena."
      }
    ]
  }
}
\end{memorytoolcode}

\textbf{Visual similarity search:} \\ \texttt{search\_similar\_images}

\begin{memorytoolcode}
{
  "name": "search_similar_images",
  "arguments": {"image_id": "img_example_002", "top_k": 1}
}
\end{memorytoolcode}

\begin{memorytoolcode}
{
  "tool": "search_similar_images",
  "arguments": {"image_id": "img_example_002", "top_k": 1},
  "result": {
    "query_image_id": "img_example_002",
    "count": 1,
    "results": [
      {
        "image_id": "img_example_003",
        "date": "2021-10-09 10:35:00",
        "caption": "An instructor guides a child riding a horse in an outdoor arena.",
        "similarity_score": 0.91
      }
    ]
  }
}
\end{memorytoolcode}

\textbf{Visual inspection:} \texttt{view\_image}

\begin{memorytoolcode}
{
  "name": "view_image",
  "arguments": {
    "image_ids": ["img_example_002", "img_example_003"],
    "prompt": "Describe the child's helmet color and the riding activity visible in these images."
  }
}
\end{memorytoolcode}

\begin{memorytoolcode}
{
  "tool": "view_image",
  "arguments": {
    "image_ids": ["img_example_002", "img_example_003"],
    "prompt": "Describe the child's helmet color and the riding activity visible in these images."
  },
  "result": {
    "images": [
      {
        "image_id": "img_example_002",
        "date": "2021-10-09 10:30:00",
        "relative_position": 0,
        "is_profile": false
      },
      {
        "image_id": "img_example_003",
        "date": "2021-10-09 10:35:00",
        "relative_position": 1,
        "is_profile": false
      }
    ],
    "analysis": "The child wears a blue helmet while riding a horse in an outdoor arena. An instructor guides the horse in the neighboring image.",
    "skipped": [],
    "calls_used": 1
  }
}
\end{memorytoolcode}

\end{document}